\documentclass[10pt]{article}

\usepackage[margin=0.90in]{geometry}
\usepackage[T1]{fontenc}
\usepackage[utf8]{inputenc}
\usepackage{libertine}
\usepackage[libertine]{newtxmath}
\usepackage{microtype}
\usepackage{amsmath,amsfonts}
\usepackage{booktabs}
\usepackage{multirow}
\usepackage{array}
\usepackage{xcolor}
\usepackage{tikz}
\usetikzlibrary{arrows.meta,positioning,calc,shapes.geometric,fit,backgrounds}
\usepackage{natbib}
\usepackage[colorlinks=true,linkcolor=blue!55!black,citecolor=blue!55!black,urlcolor=blue!55!black]{hyperref}
\usepackage[capitalize,noabbrev]{cleveref}

\definecolor{cKV}{RGB}{26,115,232}
\definecolor{cBF}{RGB}{95,99,104}
\definecolor{cMat}{RGB}{217,48,37}
\definecolor{cAccent}{RGB}{24,128,56}
\definecolor{cGlobal}{RGB}{232,113,10}

\newcommand{\R}{\mathbb{R}}
\newcommand{\Zgrid}{\mathcal{Q}}

\newcommand{\kvbits}{\textsc{KVBits}}

\title{\vspace{-1.2em}\textbf{The 2KB Token: Attending Directly to a Shared Cross-Layer KV Cache}}
\author{
  \textbf{Lucian Bicsi} \\
  {\small Hashgrid \quad $\cdot$ \quad University of Bucharest} \\
  {\small \href{https://github.com/hashgrid-labs/kvbits}{\texttt{github.com/hashgrid-labs/kvbits}}}
}
\date{\vspace{-0.8em}}

\begin{document}
\maketitle
\vspace{-1.2em}

\begin{abstract}
Long-context LLM inference is bottlenecked by the KV cache. Storing one token's keys and values in \texttt{bf16} takes \textbf{147\,KB} on Qwen3-4B (36 layers) and \textbf{262\,KB} on Qwen3-32B (64 layers), so a 24\,GB GPU runs out of memory at four concurrent 32k-token sequences on Qwen3-4B (two on Llama-3.1-8B) and a 96\,GiB GPU at five on Qwen3-32B. We compress all layers' keys and values of a token \textbf{64--128$\times$} into a single shared \textbf{2\,KB} \texttt{int4} code and attend to it \emph{directly} in a fused CUDA kernel, never unpacking keys or values back to \texttt{bf16}. Each layer reads only a depth-local cyclic slice of the code, reducing logical cache reads by \textbf{2.67$\times$} relative to \texttt{bf16}. Keeping all model weights frozen, we train the lightweight linear encoder and decoder offline in 2.3--6.4 hours on one GPU by self-distilled KL healing. Across Qwen3-4B, Llama-3.1-8B-Instruct, and 64-layer Qwen3-32B, the same 2\,KB token retains \textbf{98.8--100.6\%} of exact \texttt{bf16} on 8-task LongBench, matches \texttt{bf16} on 32k RULER needle retrieval (\textbf{100.0\%} across all four tasks including 5-hop variable tracking on Qwen3-32B), and composes with SnapKV to reach \textbf{1\,KB/token (144$\times$)} with the two-pass decoder. On one 24\,GB L4, decoding beats FlashDecoding \texttt{bf16} at matched batches (\textbf{7.9--9.0$\times$ faster} than reconstructing K/V per layer) and supports \textbf{169 simultaneous 32k sequences on Qwen3-4B and 79 on Llama-3.1-8B} ($2.96\times$ and $7.84\times$ peak throughput). On one 96\,GiB RTX PRO 6000 Blackwell ($1.8$\,TB/s), \kvbits\ scales to \textbf{1,064 simultaneous 32k sequences (34.05M tokens, 583.0 tok/s, 56.0$\times$ batch)} on Qwen3-4B and \textbf{336 (10.75M tokens, 160.3 tok/s, 84$\times$ batch, 2.87$\times$ peak throughput)} on Qwen3-32B.
\end{abstract}

\section{Introduction}
\label{sec:intro}

Serving long-context language models is limited by KV-cache memory, not compute. On Qwen3-4B (36 layers), caching one token's keys and values in \texttt{bf16} takes $147$\,KB (and $131$\,KB on Llama-3.1-8B). One 32k-token prompt takes $4.7$\,GB of cache. Serving $169$ concurrent 32k requests would require over $790$\,GB of KV cache alone, while a 24\,GB GPU runs out of memory at batch size $4$ on Qwen3-4B and batch size $2$ on Llama-3.1-8B. Even when the cache fits, every generated token must stream those gigabytes from HBM, leaving compute mostly idle.

Existing ways to shrink the KV cache face a hard tradeoff between size, accuracy, and speed:
\begin{itemize}
  \item \textbf{Per-layer quantization} (e.g., KIVI \citep{liu2024kivi}, KVQuant \citep{hooper2024kvquant}) shrinks each layer independently to $\sim 2$ bits per value ($5\text{--}8\times$ smaller after group scales), leaving the large redundancy \emph{across layers} untouched.
  \item \textbf{Token eviction} (e.g., StreamingLLM \citep{xiao2024streamingllm}, H2O \citep{zhang2023h2o}, SnapKV \citep{li2024snapkv}) meets any memory budget by dropping older tokens, which fails when a later query needs discarded context. Because our method shrinks each kept token rather than dropping tokens, it is \emph{orthogonal} to eviction and composes directly with it.
  \item \textbf{Cross-layer compression} \citep{liu2024minicache,staniszewski2026kvtc,piedpiperkv2026} reaches $20\text{--}45\times$ by sharing across depth, but slows decoding down: KVTC \citep{staniszewski2026kvtc} must decompress entropy-coded caches back to \texttt{bf16} before attention (storage-only), while PiedPiperKV \citep{piedpiperkv2026} reconstructs each layer's keys and values on the fly, decoding $1.6\text{--}2.3\times$ \emph{slower} than \texttt{bf16}.
\end{itemize}

\paragraph{Can a single 2\,KB token match \texttt{bf16} and decode \emph{faster}?}
We replace all layers' keys and values of a cached token with one shared \textbf{2\,KB} \texttt{int4} code, keeping only the first $4$ sink tokens and last $128$ recent tokens exact. Because decoding from the code is linear, attention runs \emph{directly on the 2\,KB codes} without ever materializing keys or values---a post-hoc, cross-layer \texttt{int4} generalization of Multi-Head Latent Attention (MLA; \citealt{liu2024deepseekv2}) that works on any pretrained GQA model without changing its weights. In Pass 1, we fold the key decoder into the query and score it against the codes. In Pass 2, we average the codes by the attention weights and apply the value decoder once.

There is one catch. Reading a full 2\,KB code twice per layer (once for scores, once for values) streams $4$\,KB per token per layer---the exact same memory traffic as \texttt{bf16} on Qwen3. As a result, dense code-space attention is still slightly slower than FlashDecoding \texttt{bf16}, and heuristic block skipping hurts free-running generation (\cref{sec:ablation_width}).

\paragraph{Read less per layer, train for generation.}
We break the speed wall cleanly and \emph{exactly} by letting each layer access only a subset of the 2\,KB token. Under \textbf{global + cyclic sector sharding}, every token still occupies 2\,KB total, but each layer reads and writes only $3/8$ of it: a small shared global block plus a depth-local sector that wraps around the remaining coordinates like a ring buffer. This cuts logical cache reads per layer to $1.5$\,KB/token ($2.67\times$ below \texttt{bf16}) with zero approximation, shrinks the codec matrices by $2.67\times$, and equalizes coordinate sharing across depth---cutting 32k copy errors by $30\text{--}34\%$ over non-wrapping bands at zero GPU overhead.

To preserve free-running generation, we do not rely on MSE reconstruction alone (which scores well on perplexity yet slips during multi-token copying). Keeping all LLM weights frozen, we train the lightweight linear encoder and decoder by KL distillation against the exact cache on sequences with repeated passages and long-range position jumps---a one-time offline pass taking $4\text{--}6$ hours on a single L4 GPU, with zero write-time search at inference.

\paragraph{Summary of results.}
Deployed as a drop-in Hugging Face \texttt{Cache} backend (\kvbits) with a fused CUDA decoder, we obtain the following results.
\begin{enumerate}
  \item \textbf{Near-lossless accuracy at 2\,KB/token from 4B to 32B (and 1\,KB with SnapKV).} On Qwen3-4B ($72\times$ raw, $56\times$ total at 32k), \kvbits\ retains \textbf{99.30\%} of exact \texttt{bf16} on 8-task LongBench and \textbf{97.1\%} on 32k RULER; composing with 50\% SnapKV eviction reaches \textbf{1\,KB/token (144$\times$)} at \textbf{99.37\%}. On Llama-3.1-8B-Instruct ($64\times$ raw, $2.5\%$ codec overhead), it retains \textbf{98.83\%} on LongBench and matches \texttt{bf16} on 32k RULER ($100\%$ on all needle tasks). Scaling depth to 64-layer \textbf{Qwen3-32B} at the \emph{exact same} 2\,KB/token budget (\textbf{128$\times$ raw}, $1.23\%$ codec overhead) scores \textbf{100.59\%} of exact \texttt{bf16} on LongBench ($49.62$ vs.\ $49.33$) and \textbf{100.0\%} across all four 32k RULER tasks ($1.86\times$ faster end-to-end).
  \item \textbf{Faster decoding across GPU bandwidth tiers.} On one 24\,GB L4 ($300$\,GB/s) at 32k context, \kvbits\ decodes \textbf{1.06--1.32$\times$ faster} end-to-end than FlashDecoding \texttt{bf16} at matched batch sizes (\textbf{1.44$\times$} on Qwen3-0.6B), and \textbf{7.9--9.0$\times$ faster} in attention than reconstructing K/V per layer at the same 2\,KB footprint. On one 96\,GiB RTX PRO 6000 Blackwell ($1.8$\,TB/s), \kvbits\ overtakes FlashDecoding \texttt{bf16} by $B{=}4$ on Qwen3-4B (\textbf{1.44$\times$ faster} at \texttt{bf16}'s $B{=}19$ limit in $9.5\times$ less VRAM) and reaches \textbf{2.10--2.87$\times$} higher peak serving throughput.
  \item \textbf{56--84$\times$ larger decode capacity on a single GPU.} With 32,000 tokens per sequence, \kvbits\ decodes \textbf{169} simultaneous sequences on Qwen3-4B ($5.41$M tokens) and \textbf{79} on Llama-3.1-8B ($2.53$M tokens) on one 24\,GB L4 (vs.\ \texttt{bf16} limits of $3$ and $1$), and \textbf{1,064} on Qwen3-4B ($34.05$M tokens) and \textbf{336} on Qwen3-32B ($10.75$M tokens) on one 96\,GiB Blackwell GPU (vs.\ \texttt{bf16} limits of $19$ and $4$).
  \item \textbf{Principled ablations.} We bracket \texttt{int4} from both sides ($\texttt{int1} < \texttt{int2} \ll \texttt{int4} > \texttt{int8}$), show cyclic ring-buffer sectors beat both open bands and dense codes at zero kernel overhead, and diagnose why training past the target position horizon eliminates late-context recall cliffs.
\end{enumerate}

\section{Method}
\label{sec:method}

Our method has four steps: (1) normalize all layers' keys and values into a common scale (\cref{sec:method_frame}), (2) compress each cached token into one shared 2\,KB code where each layer uses only a depth-local slice (\cref{sec:method_band}), (3) fold the decoder into the attention kernel so keys and values are never unpacked (\cref{sec:method_kernel}), and (4) train the encoder and decoder against the frozen model's output distribution (\cref{sec:method_heal}).

\paragraph{Notation.}
We consider a frozen transformer with $L$ layers, $H_q$ query heads, $H_{\mathrm{kv}}$ KV heads (GQA group size $G = H_q / H_{\mathrm{kv}}$), head dimension $d$, and rotary embeddings (RoPE; \citealt{su2024roformer}) with inverse frequencies $\omega \in \R^{d/2}$ up to a target position horizon $S_{\mathrm{pos}}$. At token position $p_t$, layer $\ell \in \{0,\dots,L{-}1\}$ produces post-RoPE keys $k_{t,\ell} \in \R^{H_{\mathrm{kv}} \times d}$ and values $v_{t,\ell} \in \R^{H_{\mathrm{kv}} \times d}$. Following \citet{xiao2024streamingllm}, we keep the first $S_{\mathrm{sink}}{=}4$ tokens and the most recent $W{=}128$ tokens exact in \texttt{bf16}. During generation, tokens leaving the window are flushed into the coded cache in blocks of $16$ so encoding runs as a batched GEMM. Every older token is stored as a single shared \texttt{int4} vector $z_t \in \Zgrid_{M}^r$ over $M{=}16$ odd levels $\Zgrid_{M} = \{-(M{-}1), -(M{-}3), \dots, M{-}1\}$ (packed two per byte, so $r{=}4{,}096$ occupies $2{,}048$ bytes).

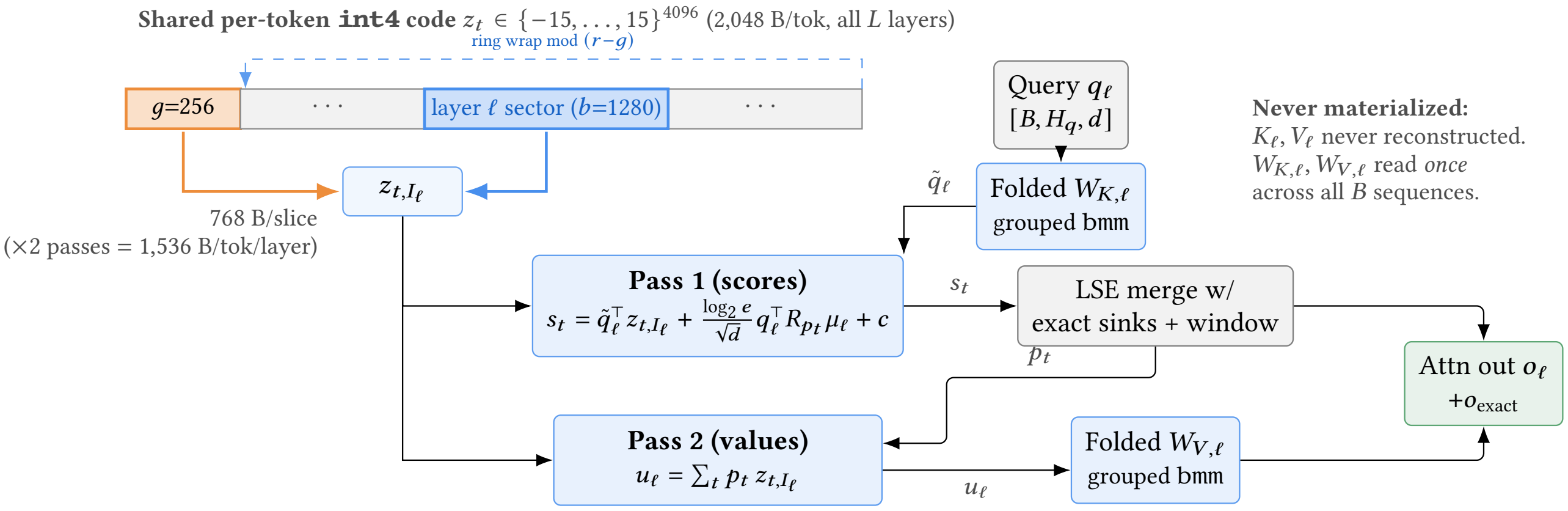
\begin{figure}[!t]
\centering
\resizebox{\textwidth}{!}{%
\begin{tikzpicture}[
  font=\footnotesize,
  >=Latex,
  box/.style={draw=black!65, rounded corners=2pt, inner sep=4pt, align=center, fill=white},
  kbox/.style={box, fill=cKV!10, draw=cKV!70},
  gbox/.style={box, fill=cGlobal!14, draw=cGlobal!80},
  mbox/.style={box, fill=black!5, draw=black!50},
  lbl/.style={font=\scriptsize\color{black!70}}
]
  \node[lbl, anchor=west] (code_lbl) at (0, 2.88) {\textbf{Shared per-token \texttt{int4} code} $z_t \in \{-15,\dots,15\}^{4096}$ (2,048 B/tok, all $L$ layers)};
  \draw[fill=cGlobal!22, draw=cGlobal!80, thick] (0,1.78) rectangle (1.15,2.18);
  \node[font=\scriptsize] at (0.575,1.98) {$g{=}256$};
  \draw[fill=black!5, draw=black!45] (1.15,1.78) rectangle (7.4,2.18);
  \draw[fill=cKV!22, draw=cKV!80, thick] (3.0,1.78) rectangle (5.45,2.18);
  \node[font=\scriptsize, text=cKV!85!black] at (4.225,1.98) {layer $\ell$ sector ($b{=}1280$)};
  \node[lbl] at (2.05,1.98) {$\cdots$};
  \node[lbl] at (6.4,1.98) {$\cdots$};
  \draw[cKV!70, dashed, ->] (7.4, 2.18) -- (7.4, 2.48) -- node[above, font=\tiny, text=cKV!85!black, yshift=-1pt] {ring wrap mod $(r{-}g)$} (1.20, 2.48) -- (1.20, 2.18);

  \draw[cGlobal!80, thick, ->] (0.575,1.75) -- (0.575,1.15) -- (2.15,1.15);
  \draw[cKV!80, thick, ->] (4.225,1.75) -- (4.225,1.15) -- (3.40,1.15);
  \node[box, fill=cKV!6, draw=cKV!65, minimum width=1.2cm] (slice) at (2.78, 1.15) {$z_{t, I_\ell}$};
  \node[lbl, anchor=east, align=right] at (2.05, 0.72) {$768$ B/slice\\($\times 2$ passes $= 1{,}536$ B/tok/layer)};

  \node[mbox] (q) at (9.4, 2.02) {Query $q_\ell$\\{\scriptsize $[B, H_q, d]$}};
  \node[kbox] (wk) at (9.4, 1.00) {Folded $W_{K,\ell}$\\{\scriptsize grouped \texttt{bmm}}};
  \draw[->] (q) -- (wk);

  \node[kbox, minimum width=3.3cm] (p1) at (5.95, 0.00) {\textbf{Pass 1 (scores)}\\{\scriptsize $s_t = \tilde{q}_\ell^\top z_{t,I_\ell} + \tfrac{\log_2 e}{\sqrt{d}} q_\ell^\top R_{p_t}\mu_\ell + c$}};
  \draw[->] (wk.west) -| node[lbl, above, pos=0.25] {$\tilde{q}_\ell$} (p1.north east);
  \draw[->] (slice.south) |- (p1.west);

  \node[mbox, minimum width=2.7cm] (sm) at (10.35, 0.00) {LSE merge w/\\exact sinks + window};
  \draw[->] (p1) -- node[lbl, above] {$s_t$} (sm);

  \node[kbox, minimum width=3.3cm] (p2) at (5.95, -1.55) {\textbf{Pass 2 (values)}\\{\scriptsize $u_\ell = \sum_t p_t\, z_{t,I_\ell}$}};
  \draw[->, rounded corners=2pt] (sm.south) -- (10.35, -0.72) -- node[lbl, above, pos=0.55] {$p_t$} (8.25, -0.72) -- (8.25, -1.38) -- (p2.east |- 0,-1.38);
  \draw[->] (slice.south) |- (p2.west);

  \node[kbox] (wv) at (10.35, -1.55) {Folded $W_{V,\ell}$\\{\scriptsize grouped \texttt{bmm}}};
  \draw[->] (p2.east |- 0,-1.65) -- node[lbl, below] {$u_\ell$} (wv.west |- 0,-1.65);
  \node[mbox, fill=cAccent!10, draw=cAccent!70] (out) at (13.65, -0.78) {Attn out $o_\ell$\\{\scriptsize $+ o_{\mathrm{exact}}$}};
  \draw[->, rounded corners=2pt] (wv.east) -| (out.south);
  \draw[->, rounded corners=2pt] (sm.east) -| (out.north);

  \node[lbl, align=left, anchor=west] at (11.2, 1.55) {\textbf{Never materialized:}\\$K_\ell, V_\ell$ never reconstructed.\\$W_{K,\ell}, W_{V,\ell}$ read \emph{once}\\across all $B$ sequences.};
\end{tikzpicture}%
}
\caption{\textbf{\kvbits\ two-pass zero-materialization decode at layer $\ell$.} Each cached token stores one shared \texttt{int4} vector $z_t$ across all $L$ layers. Layer $\ell$ reads only its active cyclic slice $I_\ell$ ($g{=}256$ global + $b{=}1{,}280$ local variables, $768$ B/slice, scanned twice for $1{,}536$ B/tok/layer total). Pass 1 computes exact log-space attention scores by projecting the query through folded $W_{K,\ell}$. Pass 2 accumulates the probability-weighted code sum $u_\ell = \sum_t p_t z_{t,I_\ell}$ and projects once through folded $W_{V,\ell}$.}
\label{fig:arch}
\end{figure}

\subsection{Preparing the Cache: RoPE Mean Removal and Whitening}
\label{sec:method_frame}

Keys and values from different layers sit on very different scales, and keys often carry a large constant bias rotated by position. Before compressing, we strip out this predictable part and put every layer in a common metric so no single layer or head dominates the shared code:
\begin{enumerate}
  \item \textbf{Subtract the rotated key mean.} A constant pre-RoPE vector $\mu_{\ell,h}$ appears after RoPE as a large position-dependent vector $R_{p_t}\mu_{\ell,h}$. We estimate $\mu_{\ell,h} = \frac{1}{N}\sum_t R_{p_t}^\top k_{t,\ell,h}$ on calibration text spanning $[0, S_{\mathrm{pos}})$ and subtract $R_{p_t}\mu_{\ell,h}$ before coding, so no bits are spent on a known function of position. At decode time, $q^\top R_{p_t}\mu_{\ell,h}$ is added back analytically (\cref{sec:method_kernel}).
  \item \textbf{Weight directions by how attention uses them.} Not all coordinates of a key or value matter equally. A key error $\delta k$ incurs expected squared logit error $\delta k^\top A_{K,\ell,h}\delta k$, where $A_{K,\ell,h} = \sum_{g=1}^{G} \mathbb{E}[q_{\ell,h,g} q_{\ell,h,g}^\top]$ is the empirical query second moment across the $G$ query heads sharing KV head $h$. Similarly, a value error $\delta v$ perturbs the layer output by $\delta v^\top A_{V,\ell,h}\delta v$, where $A_{V,\ell,h} = \sum_{g=1}^{G} W_{O,\ell,h,g}^\top W_{O,\ell,h,g}$. Multiplying by the symmetric square roots $L_{K,\ell,h} = A_{K,\ell,h}^{1/2}$ and $L_{V,\ell,h} = A_{V,\ell,h}^{1/2}$ (with eigenvalue floor $10^{-4}\bar{\lambda}$ for invertibility) turns both attention-weighted errors into ordinary Euclidean distance.
  \item \textbf{Equalize layer energy.} Each $(\ell, K)$ and $(\ell, V)$ block is scaled by scalars $w_{K,\ell}, w_{V,\ell} > 0$ to unit variance, forming the normalized layer target
  \begin{equation}
    y_{t,\ell} = \Big[\, w_{K,\ell}\,\mathrm{vec}\!\big((k_{t,\ell} - R_{p_t}\mu_\ell) L_{K,\ell}\big),\;\; w_{V,\ell}\,\mathrm{vec}\!\big(v_{t,\ell} L_{V,\ell}\big) \,\Big] \in \R^{2 H_{\mathrm{kv}} d},
    \label{eq:target}
  \end{equation}
  whose calibration mean $c_\ell = [c_{K,\ell}; c_{V,\ell}] = \mathbb{E}[y_{t,\ell}]$ is subtracted on encode and added back on decode.
\end{enumerate}
Computing this entire frame $(\mu, L, L^{-1}, w, c)$ takes $\sim 11$ seconds on four 4k calibration chunks.

\subsection{Reading Less per Layer: Global + Cyclic Sector Sharding}
\label{sec:method_band}

To decode \emph{faster} than \texttt{bf16}, each layer must read fewer bytes per token from HBM than \texttt{bf16} does. With a dense $r{=}4{,}096$ \texttt{int4} code ($2{,}048$ B/token), scanning the code twice per layer (once for scores, once for values) reads $4{,}096$ B/token/layer---identical to \texttt{bf16}'s $2 H_{\mathrm{kv}} d \times 2 = 4{,}096$ B/token/layer on Qwen3, leaving no bandwidth advantage.

Instead, every token still occupies 2\,KB ($r{=}4{,}096$), but each layer $\ell$ reads and writes only $r_{\mathrm{layer}} = g + b < r$ coordinates: $g$ shared \emph{global} coordinates at the front of the vector, plus a local \emph{sector} of $b$ coordinates that wraps around the remaining $r - g$ coordinates like a ring buffer:
\begin{equation}
  I_\ell = \{0, \dots, g{-}1\} \cup \Big\{g + \big((s_\ell{-}g{+}j) \bmod (r{-}g)\big)\Big\}_{j=0}^{b-1},
  \quad
  s_\ell = g + \left(64 \cdot \mathrm{round}\!\left(\tfrac{\ell(r{-}g)}{64 L}\right) \bmod (r{-}g)\right).
  \label{eq:band}
\end{equation}
Both $g$ and $b$ are multiples of $64$ ($32$ bytes) so GPU memory loads stay coalesced. The global coordinates carry features needed across the whole network (such as token identity), while adjacent layers share most of their local sector.

Why wrap the local sector into a ring rather than sliding an open band from $g$ to $r - b$? An open band leaves boundary layers ($\ell \approx 0$ and $\ell \approx L{-}1$) with low-degree private coordinates while crowding the middle retrieval layers (degree $13\text{--}14$ vs.\ $1\text{--}3$ at $b{=}1{,}280$ on a 28-layer model). Wrapping modulo $r - g$ gives \emph{every} local coordinate uniform degree $L b / (r - g)$ ($9.3$ on 28 layers), relieving congestion in the middle layers. Packing early (lexical) and late (semantic) layers onto shared coordinates is nearly interference-free because their subspaces are almost orthogonal. Empirically (\cref{sec:ablation_width}), cyclic sectors cut 32k copy slips by $30\text{--}34\%$ over open bands at identical memory and \textbf{0.00\,ms} GPU wrap overhead.

Encoding streams layer by layer through linear matrices $E_\ell \in \R^{2 H_{\mathrm{kv}} d \times r_{\mathrm{layer}}}$ and $D_\ell \in \R^{r_{\mathrm{layer}} \times 2 H_{\mathrm{kv}} d}$, never forming a full-depth token vector:
\begin{equation}
  h_t = \sum_{\ell=0}^{L-1} \mathrm{scatter}_{I_\ell}\!\big((y_{t,\ell} - c_\ell)\, E_\ell\big), \qquad
  z_t = \mathrm{quant}_{\Zgrid_{M}}(h_t), \qquad
  \hat{y}_{t,\ell} = z_{t,I_\ell}\, D_\ell + c_\ell,
  \label{eq:encdec}
\end{equation}
where $\mathrm{quant}_{\Zgrid_M}(h) = \mathrm{clip}\!\big(2\,\mathrm{round}((h + M - 1)/2) - (M - 1),\; -(M{-}1),\; M{-}1\big)$ rounds each coordinate to the nearest odd integer in $\Zgrid_M$ (and $\mathrm{sign}(h)$ for $M{=}2$). At $r{=}4{,}096$, $r_{\mathrm{layer}}{=}1{,}536$ ($g{=}256$, $b{=}1{,}280$), per-layer HBM reads drop to $1{,}536$ B/token/layer ($2.67\times$ below \texttt{bf16}) and codec size shrinks by $2.67\times$ ($453.8$\,MB on Qwen3-4B, or $5.6\%$ of model weights, paid back after $3{,}100$ tokens).

\paragraph{Fast initialization.}
We initialize $(E, D)$ in $\sim 14$ seconds on $16\text{k}$ calibration tokens spanning $[0, S_{\mathrm{pos}})$. First, we run randomized PCA on the global slice $[0, g)$ and then on each 128-variable local bucket over its active layers, quantizing each block to $\Zgrid_{M}$ using unit-normal optimal uniform steps \citep{max1960quantizing} and subtracting its least-squares fit from the residual. We then solve exact ridge regression for $D_\ell$ and pseudo-inverse $E_\ell$, rescale $E_\ell$ columns so $h_t$ matches the quantization spread of $\Zgrid_M$, and refit $D_\ell$ once on the quantized codes.

\subsection{Attending Directly to Codes: Folded Projections and Kernel}
\label{sec:method_kernel}

Because decoding from the 2\,KB code is linear, we never unpack keys or values at inference time. The core identity is elementary: if $\hat{k}_t \approx z_t D_K$ and $\hat{v}_t \approx z_t D_V$, then
\[
  q^\top \hat{k}_t = (q^\top D_K^\top)\, z_t^\top \qquad\text{and}\qquad \sum_t p_t \hat{v}_t = \Big(\sum_t p_t z_t\Big) D_V.
\]
We project the single query $q$ into code space \emph{once} before scanning $z_t$ (Pass 1), average the codes under the softmax weights (Pass 2), and project the single averaged code back to value space at the end.

In practice, we also fold the whitening inverses $L_\ell^{-1}$ and scales $w_\ell$ offline into per-KV-head decoder matrices so they never appear at runtime:
\begin{align}
  W_{K,\ell,h} &= \frac{\log_2 e}{\sqrt{d}\, w_{K,\ell}}\, L_{K,\ell,h}^{-1}\, D_{K,\ell,h}^\top \in \R^{d \times r_{\mathrm{layer}}}, &
  W_{V,\ell,h} &= \frac{1}{w_{V,\ell}}\, D_{V,\ell,h}\, L_{V,\ell,h}^{-1} \in \R^{r_{\mathrm{layer}} \times d},
  \label{eq:fold}
\end{align}
and similarly fold $L_\ell w_\ell$ into the encoder $E_{f,\ell}$, fold the centered means into folded biases $c_{K,\ell,h}^{\mathrm{f}} = \frac{\log_2 e}{\sqrt{d}\, w_{K,\ell}} L_{K,\ell,h}^{-1} c_{K,\ell,h}$ and $c_{V,\ell,h}^{\mathrm{f}} = \frac{1}{w_{V,\ell}} c_{V,\ell,h} L_{V,\ell,h}^{-1}$, and fold $-\sum_\ell \mathrm{scatter}_{I_\ell}(c_\ell E_\ell)$ into one encoder bias vector $e_{\mathrm{bias}} \in \R^r$. Storing each matrix in \texttt{fp16} with a per-head \texttt{fp32} peak scale preserves full accuracy ($2.08\times 10^{-4}$ folded encoder relative error).

For query $q_{\ell,h,g} \in \R^d$, the exact base-2 attention score for coded token $t$ is then
\begin{equation}
  s_t \;=\; \frac{\log_2 e}{\sqrt{d}}\, q^\top \hat{k}_{t,\ell}
  \;=\; \underbrace{\big(q^\top W_{K,\ell,h}\big)}_{\tilde{q} \in \R^{r_{\mathrm{layer}}}} z_{t, I_\ell}^\top
  \;+\; q^\top c_{K,\ell,h}^{\mathrm{f}}
  \;+\; \sum_{j=0}^{d/2-1} \Big(A_j \cos(p_t \omega_j) + B_j \sin(p_t \omega_j)\Big),
  \label{eq:pass1}
\end{equation}
where $A_j, B_j$ depend only on $q$ and $\mu_{\ell,h}$. After combining scores with the exact sinks and window via log-sum-exp to get normalized weights $p_t = 2^{s_t - m} / Z$, the coded value output is
\begin{equation}
  o_{\mathrm{code}} \;=\; \sum_{t} p_t \hat{v}_{t,\ell}
  \;=\; \left(\sum_{t} p_t\, z_{t, I_\ell}\right) W_{V,\ell,h}
  \;+\; \left(\sum_{t} p_t\right) c_{V,\ell,h}^{\mathrm{f}}.
  \label{eq:pass2}
\end{equation}

\paragraph{GPU kernel and batching.}
Each byte of $Z_p \in \texttt{uint8}^{B \times S \times (r/2)}$ packs an even coordinate in the low nibble and an odd one in the high nibble, with $(W_{K,\ell}, W_{V,\ell})$ ordered as $[\text{even} \mid \text{odd}]$. The reference Triton implementation uses two passes.
\begin{itemize}
  \item \textbf{Branchless nibble unpacking.} Each 4-bit nibble $v \in \{0,\dots,15\}$ is converted to $v{-}8$ in \texttt{fp16} with a single bitwise OR into the IEEE-754 $2^{10}$ exponent (\texttt{0x6400}), a bitcast to \texttt{fp16}, and subtracting $1032.0$. The odd-grid map $2v{-}15 = 2(v{-}8){+}1$ folds the $2\times$ into $\tilde{q}$ and $+1$ into the scalar offset.
  \item \textbf{Coalesced sector loads.} Pass 1 loads $(B_T{=}64, B_K{=}128/256)$ byte tiles (reaching $219$\,GB/s on L4's $300$\,GB/s HBM). For tile start $k_0$ and lane offset $j \in \{0,\dots,B_K{-}1\}$, each byte column computes $\mathrm{col}_{\mathrm{raw}} = \mathbf{1}[k_0 < g/2]\,k_0 + \mathbf{1}[k_0 \ge g/2](s_\ell/2 + k_0 - g/2) + j$ followed by a single branchless ring wrap $\mathrm{col} = \mathrm{col}_{\mathrm{raw}} - \mathbf{1}[\mathrm{col}_{\mathrm{raw}} \ge r/2](r/2 - g/2)$, adding $0.00$\,ms overhead over open bands ($12.14$ vs.\ $12.16$\,ms in a 36-layer 32k kernel microbenchmark). The RoPE mean uses trigonometric angle addition so each 64-token tile evaluates only $d/2$ sines and cosines.
  \item \textbf{Batch-amortized projections.} For batch size $B > 1$, projecting $q$ through $W_{K,\ell}$ and $u$ through $W_{V,\ell}$ uses one grouped \texttt{bmm} of shape $[H_{\mathrm{kv}}, B G, d] \times [H_{\mathrm{kv}}, d, r_{\mathrm{layer}}]$, reading $W_{K,\ell}$ and $W_{V,\ell}$ \emph{once} for all $B$ sequences. The decoder splits the token range across thread blocks, and the encoder batches evicted tokens in groups of 16.
\end{itemize}
Across unit tests up to $S{=}40{,}000$ (including a flat-softmax worst case that previously overflowed \texttt{fp16}), open and cyclic sector-sharded layers (including wrapping layers), and $B{=}4$ batches, the kernel matches fp32 decoded attention to $\le 1.53\times 10^{-3}$ relative error ($5.8\times 10^{-4}$ worst-layer error inside Qwen3-0.6B).

\paragraph{Fused online softmax.}
For dense decode (default in \texttt{KVBitsCache}), we fuse both passes into one cooperative CUDA kernel compiled at runtime for the target SM architecture (\texttt{sm\_89} Ada L4: 159 registers/thread, zero spills; \texttt{sm\_120} Blackwell: 157 registers/thread, zero spills). Each 384-thread block processes 16 query heads over 32-token tiles, staging each 768-byte sector once in shared memory to compute scores and accumulate values while rescaling running denominators and sums by $2^{m-m'}$. Merging partial sums with the exact sinks and window eliminates the $B\times H_q\times S$ score matrix. Because each block occupies one SM, we choose token splits per batch to minimize wave-quantized scan plus reduction cost across the device's SM count (58 SMs on L4, 188 SMs on RTX PRO 6000 Blackwell) while capping partial sums ($B \cdot \text{splits} \le 308$, $\le 59.8$\,MB; $32.19$ vs.\ $729.97$\,MB two-pass at $B{=}160$). Standalone LongBench, RULER, and batched decode use this kernel on all 4B--32B models; SnapKV, prefill, materialization, and ablations retain the two-pass kernel.

\subsection{Training for Free-Running Generation: KL Healing}
\label{sec:method_heal}

Minimizing reconstruction MSE on calibration text gives good perplexity and teacher-forced retrieval (\cref{sec:qwen06b}), yet breaks down during free-running generation: on Qwen3-0.6B at 32k context, a frozen MSE decoder copies only $18\%$ of planted 48-token spans cleanly (median $14$ tokens before its first slip). Once the model generates freely, a single wrong token derails the rest of the copy.

To fix this, we keep all LLM weights frozen and train only $(E, D)$ so that the model reading the 2\,KB codes matches the next-token distribution of the exact cache:
\begin{equation}
  \mathcal{L}(E, D) \;=\; \frac{1}{T - W} \sum_{t=W}^{T-1}
  D_{\mathrm{KL}}\!\Big( p_{\mathrm{full}}(\cdot \mid x_{\le t}) \;\big\|\; p_{\mathrm{code}}(\cdot \mid x_{\le t}; E, D) \Big).
  \label{eq:heal}
\end{equation}
Gradients pass through rounding via straight-through estimation \citep{bengio2013ste} ($\partial \tilde{z}/\partial h = 1$ in the backward pass, clamped to $[-M{+}1, M{-}1]$ for $M \le 4$). We use block-sparse FlexAttention for the exact sliding window, activation checkpointing across layers, and coordinate-normalized Adam (scaling each variable's step by its own mean parameter magnitude, since coordinates span $100\times$ in scale). Three training details matter most:
\begin{enumerate}
  \item \textbf{Repeat-copy passages.} The last quarter of each training sequence ($n_{\mathrm{rep}} = T/4$) repeats random 32--256 token spans from earlier in the same sequence. The objective is still pure self-distilled KL (no task labels), forcing $(E, D)$ to preserve the sharp keys needed for verbatim recall.
  \item \textbf{Position jumps.} Adding one random offset $o \in [0, S_{\mathrm{pos}} - T]$ to a contiguous sequence undersamples positions near $S_{\mathrm{pos}}$ and never trains attention across distances $> T$. We sample tail offsets uniformly and insert a random position gap before the repeat segment, covering relative distances up to $32\text{k}$.
  \item \textbf{Position margin past the target horizon.} Because repeat sources are drawn from $[0, T - n_{\mathrm{rep}})$, setting $S_{\mathrm{pos}} = 32{,}768$ leaves positions above $30{,}720$ untrained as copy sources, creating a sharp recall drop for tokens generated past 32k (\cref{sec:ablation_heal}). Setting $S_{\mathrm{pos}} = 36{,}864$ ($+4\text{k}$ margin) removes this boundary cliff.
\end{enumerate}

\section{Experiments}
\label{sec:experiments}

\subsection{Setup}
\label{sec:setup}

\paragraph{Models and cache budget.}
We test four pretrained GQA models spanning $0.6\text{B}$ to $32\text{B}$ parameters ($28\text{--}64$ layers) across two distinct families:
\begin{itemize}
  \item \textbf{Qwen3-0.6B-Base} \citep{yang2025qwen3}: 28 layers ($16$Q/$8$KV, $d{=}128$), $114.7$\,KB/token in \texttt{bf16}.
  \item \textbf{Qwen3-4B} \citep{yang2025qwen3}: 36 layers ($32$Q/$8$KV, $d{=}128$), $147.5$\,KB/token in \texttt{bf16}.
  \item \textbf{Meta-Llama-3.1-8B-Instruct} \citep{dubey2024llama3}: 32 layers ($32$Q/$8$KV, $d{=}128$, no QK-norm, piecewise Llama-3 RoPE), $131.1$\,KB/token in \texttt{bf16}.
  \item \textbf{Qwen3-32B} \citep{yang2025qwen3}: 64 layers ($64$Q/$8$KV, $d{=}128$), $262.1$\,KB/token in \texttt{bf16}.
\end{itemize}
Unless noted otherwise, \kvbits\ uses the \emph{exact same} configuration across all four models: a 2\,KB per-token code ($r{=}4{,}096$ \texttt{int4} values), $r_{\mathrm{layer}}{=}1{,}536$ active coordinates per layer ($g{=}256$ global plus $b{=}1{,}280$ local), $4$ exact sink tokens, a $128$-token exact recent window, and block flush size $16$. This shrinks every coded token to $2$\,KB (\textbf{72$\times$ raw} on Qwen3-4B, \textbf{64$\times$} on Llama-3.1-8B, and \textbf{128$\times$} on Qwen3-32B). Including the fixed $132$-token exact buffer ($19.5$\,MB on Qwen3-4B; $34.6$\,MB on Qwen3-32B), a 32k-token cache totals $84.7$\,MB vs.\ $4.72$\,GB on Qwen3-4B (\textbf{56$\times$ total}, approaching $67\times$ at 128k) and $99.9$\,MB vs.\ $8.39$\,GB on Qwen3-32B (\textbf{84$\times$ total}).

\paragraph{Training and holdouts.}
KL healing trains only on WikiText-2 train and Python source files (plus self-generated text on Qwen3-0.6B), using batch size 1 of length $T$ ($n_{\mathrm{rep}}{=}T/4$ repeat tokens, $S_{\mathrm{pos}}{=}36{,}864$) and coordinate-normalized Adam ($\beta_1{=}0.9$, $\beta_2{=}0.999$, 20-step warmup, cosine decay to $0.1\times$ base lr). Main models train for $3{,}600$ steps ($1{,}200$ steps at $2{\times}10^{-3}$, then $2{,}400$ at $5{\times}10^{-4}$): Qwen3-4B ($T{=}4{,}096$, $6.4$\,h on L4), Llama-3.1-8B ($T{=}2{,}048$, $3.9$\,h on L4), and Qwen3-32B ($T{=}2{,}048$, $2.3$\,h on one 96\,GiB RTX PRO 6000 Blackwell). Fast ablations in \cref{sec:ablations} use $600$ steps on Qwen3-0.6B ($T{=}8{,}192$, $55$\,min). All evaluation benchmarks---LongBench, RULER, and arXiv---are strictly held out.

\paragraph{Runtime and fair speed baseline.}
All 4B--32B evaluations run through our drop-in Hugging Face cache (\texttt{KVBitsCache}) with standard \texttt{model.generate()} and no model patching. Primary 4B/8B timing runs on one 24\,GB NVIDIA L4 ($300$\,GB/s HBM, 58 SMs), and high-bandwidth / 32B scaling runs on one 96\,GiB NVIDIA RTX PRO 6000 Blackwell Server ($1.8$\,TB/s GDDR7, 188 SMs), both with CUDA graphs and L2 cache flushes between iterations. For a fair \texttt{bf16} speed baseline, we use a mask-free static cache that dispatches PyTorch FlashDecoding (Hugging Face's default \texttt{StaticCache} passes a dense mask that slows \texttt{bf16} by $4\times$ to $215$\,ms).

\subsection{Long-Context Accuracy on Qwen3-4B (\texorpdfstring{72$\times$}{72x} Compression)}
\label{sec:qwen4b_acc}

\paragraph{Official LongBench.}
We evaluate Qwen3-4B (non-thinking mode, middle truncation at $31{,}500$ tokens) on 8 official LongBench tasks \citep{bai2024longbench} covering QA, retrieval, summarization, and code completion ($50$ prompts/task = $400$ prompts/arm). With the fused CUDA decoder, our 2\,KB token scores \textbf{56.91 vs.\ 57.31} (\textbf{99.30\%} of exact \texttt{bf16}) and achieves 100\% on passage retrieval (\cref{tab:longbench}). At the same byte budget, StreamingLLM scores 40.19 and SnapKV \citep{li2024snapkv} scores 54.87. KIVI-2 scores 56.62 with a $13.5\times$ larger cache.

Because token eviction is \emph{orthogonal} to \kvbits, the two compose directly: pooling SnapKV's observation-window votes across layers to evict $50\%$ of prompt tokens and storing the surviving tokens as 2\,KB \kvbits\ codes (\textbf{1\,KB/token, 144$\times$ raw compression}) retains \textbf{56.95 (99.37\% of exact \texttt{bf16})} using the two-pass kernel.

\begin{table}[!ht]
\centering
\caption{\textbf{Official 8-task LongBench on Qwen3-4B} (50 prompts/task = 400 prompts/arm; Qasper, MultiFieldQA, HotpotQA, 2WikiMQA, TriviaQA, PassageRetrieval, GovReport, LCC). The fused kernel retains \textbf{99.30\%} of the \texttt{bf16} score. The two-pass kernel with 50\% SnapKV eviction retains 99.37\% at 1\,KB/token.}
\label{tab:longbench}
\footnotesize
\setlength{\tabcolsep}{3.3pt}
\begin{tabular}{@{}l r c c c c c c c c c@{}}
\toprule
Method & B/tok (ratio) & Qasp & MFQA & Hotp & 2Wiki & Triv & PassR & GovR & LCC & \textbf{Avg (\% bf16)} \\
\midrule
Exact \texttt{bf16} & 147,456 ($1\times$) & 44.09 & 58.68 & 56.89 & 41.73 & 86.60 & 100.0 & 15.73 & 54.75 & \textbf{57.31} (100\%) \\
\midrule
StreamingLLM ($4{+}444$) & 2,064 ($71\times$) & 22.19 & 33.24 & 41.40 & 33.88 & 81.78 & 42.00 & 12.81 & 54.23 & 40.19 (70.1\%) \\
SnapKV ($448$ tok, orthog.) & 2,064 ($71\times$) & 35.04 & 53.90 & 55.94 & 41.01 & 86.60 & 100.0 & 13.65 & 52.83 & 54.87 (95.7\%) \\
KIVI-2 ($g{=}32$, $W{=}128$) & 27,648 ($5.3\times$) & 41.92 & 54.99 & 58.07 & 41.66 & 86.60 & 98.00 & 16.14 & 55.55 & 56.62 (98.8\%) \\
\midrule
\textbf{\kvbits\ (2\,KB/tok)} & \textbf{2,048 (72$\times$)} & \textbf{42.60} & \textbf{53.88} & \textbf{56.77} & \textbf{43.35} & \textbf{85.27} & \textbf{100.0} & \textbf{16.02} & \textbf{57.36} & \textbf{56.91 (99.30\%)} \\
\textbf{\kvbits\ + SnapKV (50\%)} & \textbf{1,024 (144$\times$)} & \textbf{42.95} & \textbf{54.51} & \textbf{56.77} & \textbf{43.06} & \textbf{85.93} & \textbf{100.0} & \textbf{15.64} & \textbf{56.77} & \textbf{56.95 (99.37\%)} \\
\bottomrule
\end{tabular}
\end{table}

\paragraph{32k free-running RULER and perplexity.}
On 32,000-token free-running RULER \citep{hsieh2024ruler} (\cref{tab:ruler}, 10 trials/task), \kvbits\ scores $100\%$ on single-needle, multi-key, and multi-value retrieval ($85.0\%$ vs.\ $87.5\%$ overall). On 8k post-window perplexity ($8 \times 8\text{k}$ tokens), unseen arXiv stays within $+1.48\%$ of exact \texttt{bf16} (while WikiText-2 test improves $-2.56\%$, reflecting mild in-domain adaptation from WikiText-2 train healing).

\begin{table}[!ht]
\centering
\caption{\textbf{Qwen3-4B 32k free-running RULER and 8k post-window perplexity} (unseen arXiv and WikiText-2 test, $8\times 8\text{k}$ tokens).}
\label{tab:ruler}
\footnotesize
\setlength{\tabcolsep}{4.5pt}
\begin{tabular}{@{}l cccc c cc@{}}
\toprule
& \multicolumn{5}{c}{32,000-token RULER (free-running)} & \multicolumn{2}{c}{8k PPL (post-window)} \\
\cmidrule(lr){2-6}\cmidrule(lr){7-8}
Method & S-NIAH & MK-NIAH & MV-NIAH & VT (5-hop) & \textbf{Mean} & Unseen arXiv & WikiText-2 \\
\midrule
Exact \texttt{bf16} & 100.0\% & 100.0\% & 100.0\% & 50.0\% & 87.5\% & 11.394 & 11.775 \\
\textbf{\kvbits\ (2\,KB/tok, 72$\times$)} & \textbf{100.0\%} & \textbf{100.0\%} & \textbf{100.0\%} & \textbf{40.0\%} & \textbf{85.0\%} & \textbf{11.563} (+1.48\%) & \textbf{11.474} ($-2.56\%$) \\
\bottomrule
\end{tabular}
\end{table}

\subsection{Decode Speed, Batched Serving Throughput, and Zero-Materialization Gain}
\label{sec:speed}

\paragraph{End-to-end 32k latency and batched serving.}
At $B=1$ the fused decoder generates 20.8 tok/s versus 18.6 for \texttt{bf16}. Our separate prefill test measured 12.21 vs.\ 12.23\,s and 11.76 vs.\ 15.40\,GB peak memory. Across matched batches ($B=1,2,3$), \kvbits\ delivers 1.12--1.32$\times$ the throughput of \texttt{bf16} (\cref{tab:batch}). Peak throughput across tested batches rises from 33.0 tok/s at $B=3$ to 97.9 tok/s at $B=96$ (2.96$\times$), holding a 93.7--97.6 tok/s plateau through the capacity limit of $B=169$ (95.9 tok/s in the sweep, 97.1 tok/s in an isolated repeat), where \kvbits\ holds 5.408M cached tokens in 23.02\,GB before graph capture.

\paragraph{Measurement protocol.}
Both paths decode at position 32,000 on synthetic caches, reporting the median of 20 L2-flushed CUDA Graph replays after warmup (plus amortized 16-token block encoding for \kvbits). VRAM is live PyTorch allocation before capture; ratios use unrounded latencies. We verify cache release between batches, probe by $+1$ from $B{=}163$ (Qwen) and $B{=}76$ (Llama), and confirm both endpoints and endpoint timing in fresh processes (peak PyTorch allocations: $23.27$ and $23.26$\,GB). Simultaneous prefill can require more memory.

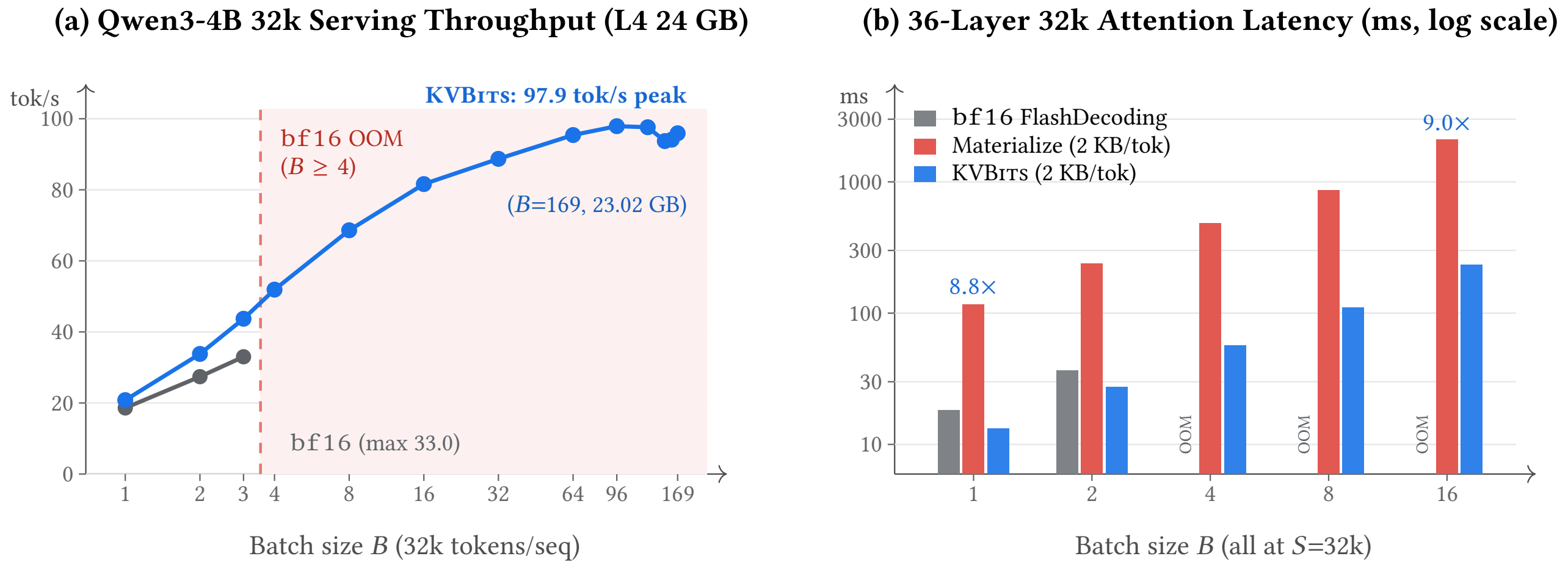
\begin{figure}[!ht]
\centering
\resizebox{\textwidth}{!}{%
\begin{tikzpicture}[font=\footnotesize]
  \begin{scope}[xshift=0cm]
    \node[font=\small\bfseries, anchor=south] at (3.2, 4.30) {(a) Qwen3-4B 32k Serving Throughput (L4 24 GB)};
    \draw[->, black!70] (0,0) -- (6.5,0) node[below, yshift=-14pt, xshift=-90pt] {Batch size $B$ (32k tokens/seq)};
    \draw[->, black!70] (0,0) -- (0,3.95) node[left, yshift=-4pt, xshift=-4pt, font=\scriptsize] {tok/s};
    \foreach \v in {0,20,40,60,80,100}{
      \pgfmathsetmacro{\yy}{\v*0.036}
      \draw[black!10] (0,\yy) -- (6.3,\yy);
      \draw[black!60] (-0.07,\yy) -- (0,\yy) node[left, font=\scriptsize] {\v};
    }
    \foreach \x/\lbl in {0.400/1, 1.157/2, 1.599/3, 1.913/4, 2.670/8, 3.427/16, 4.183/32, 4.940/64, 5.383/96, 6.000/169}{
      \draw[black!60] (\x,-0.07) -- (\x,0) node[below, font=\scriptsize] {\lbl};
    }
    \fill[cMat!7] (1.771,0) rectangle (6.3,3.7);
    \draw[cMat!65, dashed, thick] (1.771,0) -- (1.771,3.7);
    \node[cMat!85!black, font=\scriptsize, anchor=north west, align=left] at (1.851, 3.62) {\texttt{bf16} OOM\\($B \ge 4$)};

    \draw[cBF, very thick] (0.400,0.6696) -- (1.157,0.9864) -- (1.599,1.1880);
    \foreach \x/\y in {0.400/0.6696, 1.157/0.9864, 1.599/1.1880}{
      \fill[cBF] (\x,\y) circle (2.2pt);
    }
    \node[cBF, font=\scriptsize, anchor=north west] at (1.95, 0.54) {\texttt{bf16} (max 33.0)};

    \draw[cKV, very thick] (0.400,0.7488) -- (1.157,1.2168) -- (1.599,1.5732) -- (1.913,1.8684) -- (2.670,2.4696) -- (3.427,2.9376) -- (4.183,3.1932) -- (4.940,3.4344) -- (5.383,3.5244) -- (5.697,3.5136) -- (5.870,3.3732) -- (5.940,3.3876) -- (6.000,3.4524);
    \foreach \x/\y in {0.400/0.7488, 1.157/1.2168, 1.599/1.5732, 1.913/1.8684, 2.670/2.4696, 3.427/2.9376, 4.183/3.1932, 4.940/3.4344, 5.383/3.5244, 5.697/3.5136, 5.870/3.3732, 5.940/3.3876, 6.000/3.4524}{
      \fill[cKV] (\x,\y) circle (2.3pt);
    }
    \node[cKV!90!black, font=\scriptsize\bfseries, anchor=south east] at (6.22, 3.58) {\kvbits: 97.9 tok/s peak};
    \node[cKV!80!black, font=\scriptsize, anchor=north east] at (6.22, 2.95) {($B{=}169$, 23.02 GB)};
  \end{scope}

  \begin{scope}[xshift=8.2cm]
    \node[font=\small\bfseries, anchor=south] at (3.2, 4.30) {(b) 36-Layer 32k Attention Latency (ms, log scale)};
    \draw[->, black!70] (0,0) -- (6.5,0) node[below, yshift=-14pt, xshift=-90pt] {Batch size $B$ (all at $S{=}32\text{k}$)};
    \draw[->, black!70] (0,0) -- (0,3.95) node[left, yshift=-4pt, xshift=-4pt, font=\scriptsize] {ms};
    \foreach \v/\yy in {10/0.30, 30/0.935, 100/1.63, 300/2.265, 1000/2.96, 3000/3.595}{
      \draw[black!10] (0,\yy) -- (6.3,\yy);
      \draw[black!60] (-0.07,\yy) -- (0,\yy) node[left, font=\scriptsize] {\v};
    }
    \foreach \x/\lbl/\hbf/\hmat/\hkv in {
      0.8/1/0.648/1.715/0.461,
      2.0/2/1.047/2.134/0.883,
      3.2/4/0/2.542/1.305,
      4.4/8/0/2.878/1.688,
      5.6/16/0/3.390/2.118
    }{
      \draw[black!60] (\x,-0.07) -- (\x,0) node[below, font=\scriptsize] {\lbl};
      \ifdim \hbf pt > 0pt
        \fill[cBF!80] (\x-0.36, 0) rectangle (\x-0.14, \hbf);
      \else
        \node[cBF, font=\tiny, rotate=90, anchor=west] at (\x-0.25, 0.08) {OOM};
      \fi
      \fill[cMat!80] (\x-0.11, 0) rectangle (\x+0.11, \hmat);
      \fill[cKV!90] (\x+0.14, 0) rectangle (\x+0.36, \hkv);
    }
    \node[cKV!90!black, font=\scriptsize\bfseries] at (0.80, 1.90) {$8.8\times$};
    \node[cKV!90!black, font=\scriptsize\bfseries] at (5.60, 3.56) {$9.0\times$};
    \fill[cBF!80] (0.2, 3.52) rectangle (0.42, 3.68); \node[anchor=west, font=\scriptsize] at (0.46, 3.60) {\texttt{bf16} FlashDecoding};
    \fill[cMat!80] (0.2, 3.24) rectangle (0.42, 3.40); \node[anchor=west, font=\scriptsize] at (0.46, 3.32) {Materialize (2 KB/tok)};
    \fill[cKV!90] (0.2, 2.96) rectangle (0.42, 3.12); \node[anchor=west, font=\scriptsize] at (0.46, 3.04) {\kvbits\ (2 KB/tok)};
  \end{scope}
\end{tikzpicture}%
}
\caption{\textbf{Systems performance on Qwen3-4B at $S{=}32{,}000$ on a single 24 GB NVIDIA L4.} (a) Real-model CUDA-graphed serving throughput (including amortized encoding): \kvbits\ beats FlashDecoding \texttt{bf16} at $B{=}1\text{--}3$ and reaches $B{=}169$ (5.408M cached tokens). Peak throughput is 2.96$\times$ the \texttt{bf16} peak. (b) Two-pass attention latency at matched $2{,}048$ B/token ($72\times$) cache size: attending directly in code space is \textbf{7.9--9.0$\times$ faster} than reconstructing K/V per layer.}
\label{fig:speed}
\end{figure}

\paragraph{Why attending directly in code space matters.}
Cross-layer compression alone does not guarantee speed. In \cref{fig:speed}(b), we compare 36-layer 32k attention against a cuBLAS materialize-then-attend baseline (PiedPiperKV style \citep{piedpiperkv2026}) at the \emph{exact same} 2\,KB/token cache: a shared \texttt{bf16} latent ($1{,}024$ dims) unpacked to $K_\ell, V_\ell$ per layer before FlashDecoding. Reconstructing K/V takes $115.9$\,ms at $B{=}1$ and $2{,}102.7$\,ms at $B{=}16$. Attending directly to the 2\,KB codes takes \textbf{13.21\,ms} at $B{=}1$ (\textbf{8.77$\times$ faster}) and \textbf{232.61\,ms} at $B{=}16$ (\textbf{9.04$\times$ faster}).

\begin{table}[!ht]
\centering
\caption{\textbf{Qwen3-4B batched 32k decode on one 24 GB L4} (real model, CUDA graph; \kvbits\ includes amortized 16-token encode, $1.00\text{--}2.81$ ms/step). Exact \texttt{bf16} uses a mask-free static cache dispatching FlashDecoding.}
\label{tab:batch}
\small
\begin{tabular}{@{}r r ccc ccc@{}}
\toprule
& & \multicolumn{3}{c}{Exact \texttt{bf16} (FlashDecoding)} & \multicolumn{3}{c}{\textbf{\kvbits\ (2\,KB/tok, $72\times$ raw / $56\times$ total)}} \\
\cmidrule(lr){3-5}\cmidrule(lr){6-8}
$B$ & Cached tok & Latency (ms) & Throughput & VRAM & Latency (ms) & Throughput & VRAM \\
\midrule
1 & 32k & 53.84 & 18.6 tok/s & 12.87 GB & \textbf{48.18} ($1.12\times$) & \textbf{20.8 tok/s} & \textbf{8.69 GB} \\
2 & 64k & 72.90 & 27.4 tok/s & 17.59 GB & \textbf{59.13} ($1.23\times$) & \textbf{33.8 tok/s} & \textbf{8.78 GB} \\
3 & 96k & 90.86 & 33.0 tok/s & 22.31 GB & \textbf{68.59} ($1.32\times$) & \textbf{43.7 tok/s} & \textbf{8.86 GB} \\
4 & 128k & OOM & -- & -- & \textbf{77.03} & \textbf{51.9 tok/s} & \textbf{8.95 GB} \\
8 & 256k & -- & -- & -- & \textbf{116.55} & \textbf{68.6 tok/s} & \textbf{9.29 GB} \\
16 & 512k & -- & -- & -- & \textbf{196.18} & \textbf{81.6 tok/s} & \textbf{9.99 GB} \\
32 & 1.024M & -- & -- & -- & \textbf{360.85} & \textbf{88.7 tok/s} & \textbf{11.38 GB} \\
64 & 2.048M & -- & -- & -- & \textbf{671.19} & \textbf{95.4 tok/s} & \textbf{14.10 GB} \\
96 & 3.072M & -- & -- & -- & \textbf{980.92} & \textbf{97.9 tok/s} & \textbf{16.83 GB} \\
169 & 5.408M & -- & -- & -- & \textbf{1762.62} & \textbf{95.9 tok/s} & \textbf{23.02 GB} \\
170 & 5.44M & -- & -- & -- & OOM & -- & -- \\
\bottomrule
\end{tabular}
\end{table}

\subsection{Free-Running Generation and Capacity Baselines on Qwen3-0.6B}
\label{sec:qwen06b}

To stress-test multi-token generation directly, we run a held-out 32k free-running copy benchmark on Qwen3-0.6B-Base ($56\times$ raw, $45.7\times$ total; 40 prompts, 120 unseen arXiv spans per phase, plus 20 open-text continuations). In \textbf{Phase A}, the model must freely copy a 48-token span planted deep inside the 32k prompt. In \textbf{Phase B}, the model reads new spans through its own compressed cache past position $32{,}000$ and recalls them once they leave the exact window. We report normalized edit similarity ($1 - d_{\mathrm{edit}}/48$), the fraction of \texttt{bf16}'s gain over the exact window preserved ($\mathrm{Kept}$), open-text KL to \texttt{bf16} (with its ratio to the window-only KL), and on paired 32k copy probes: \textbf{Prefix/48} (tokens matched before the first wrong token), \textbf{Slips/100} (first-mismatch rate per 100 generated tokens across spans), and \textbf{filler KL} (KL to \texttt{bf16} on non-copied text).

\cref{tab:qwen06b} highlights two gains from sharding and KL healing. First, real-model 32k decode drops from $30.9$\,ms to \textbf{14.9\,ms} (\textbf{1.44$\times$ faster} than \texttt{bf16}'s $21.5$\,ms) in $1.72$\,GB VRAM (vs.\ $4.96$\,GB \texttt{bf16}). Second, Phase A recall jumps from $0.54$ (frozen MSE) to \textbf{0.916} (median $48/48$ exact tokens, with no late-prompt drop), while 384-token open-text KL stays at $0.048$ nats ($12.4\times$ closer to \texttt{bf16} than the window alone). On 60 paired 32k copy-slip prompts, our sharded model reaches \textbf{0.71} slips/100 ($72.2\%$ perfect spans), beating a dense $r{=}4{,}096$ healed model ($0.87$ slips/100, $28.7$\,ms step, $2.36$\,GB VRAM) at $2\times$ faster attention and $2.4\times$ smaller codec state ($0.43$\,GB, paid back after $3{,}795$ tokens).

\begin{table}[!ht]
\centering
\caption{\textbf{Qwen3-0.6B-Base 32k free-running generation} (real decode kernel, CUDA graph incl.\ encode, L4 batch 1). \texttt{frozen W} is evaluated on \texttt{gen} (20 prompts); \kvbits, \texttt{bf16}, and window on held-out \texttt{gen2} (40 prompts, 120 spans/phase).}
\label{tab:qwen06b}
\footnotesize
\setlength{\tabcolsep}{3.8pt}
\begin{tabular}{@{}l cc cccc@{}}
\toprule
Method & Step (ms) & VRAM & Phase A (sim/perf/Kept) & Phase B (sim/perf/Kept) & Open KL (ratio) & Slips/100 \\
\midrule
Exact \texttt{bf16} & 21.5 & 4.96 GB & 0.887 / 80\% / 1.000 & 0.954 / 95\% / 1.000 & 0.000 (0.000) & 0.43 \\
Window only ($4{+}128$) & -- & -- & 0.044 / \phantom{0}0\% / 0.000 & 0.041 / \phantom{0}0\% / 0.000 & 0.598 (1.000) & -- \\
\midrule
Frozen W (dense 4k, MSE) & 30.9 & 2.11 GB & 0.523 / 18\% / 0.54\phantom{0} & 0.508 / 15\% / 0.52\phantom{0} & 0.047 (0.090) & 3.03 \\
\textbf{\kvbits\ (2\,KB/tok, 45.7$\times$)} & \textbf{14.9} ($1.44\times$) & \textbf{1.72 GB} & \textbf{0.816 / 64\% / 0.916} & \textbf{0.723 / 45\% / 0.746} & \textbf{0.048 (0.081)} & \textbf{0.71} \\
\bottomrule
\end{tabular}
\end{table}

\paragraph{Why per-layer methods cannot reach 2\,KB/token.}
Even before KL healing, on 80 held-out 32k arXiv copy prompts (measuring $\mathrm{Lost}$, the fraction of retrieval NLL lost relative to \texttt{bf16}), our shared code ($2.5$\,KB/token total at 32k including the 132 exact sink/window tokens) loses only $\mathrm{Lost} = 0.078$ (32k PPL $10.90$ vs.\ $10.30$ exact). In the same whitened frame, per-layer baselines fall far short. Product quantization \citep{jegou2011pq,zhang2024pqcache} collapses even at $8.5$\,KB/token ($\mathrm{Lost} = 0.97$) because k-means centroids shrink fine key details. StreamingLLM at matched $2.5$\,KB/token loses $\mathrm{Lost} = 0.94$. Lexico-style sparse coding \citep{kim2024lexico} still loses $0.38$ at $9.4$\,KB/token ($3.75\times$ our total bytes), and KIVI-2 matches our retrieval only at $21.9$\,KB/token ($8.7\times$ our total bytes, $\mathrm{Lost} = 0.103$).

\subsection{Cross-Architecture Scaling: Meta-Llama-3.1-8B-Instruct}
\label{sec:llama}

Does the 2\,KB token generalize beyond Qwen3? We test \textbf{Meta-Llama-3.1-8B-Instruct} \citep{dubey2024llama3}, which differs in two key ways: it has no QK-norm and uses piecewise Llama-3 RoPE frequencies. Keeping the exact same cyclic-sector setup ($r{=}4{,}096$, $r_{\mathrm{layer}}{=}1{,}536$, $g{=}256$) compresses each token $64\times$ raw to 2\,KB, while the folded codec takes only \textbf{403.4\,MB ($2.5\%$ of model weights)}, paid back after $3{,}075$ tokens. Notably, KL healing converges even lower than on Qwen3-4B ($0.0259$ repeat KL, $0.0376$ filler KL after $3{,}600$ steps), suggesting that larger models have at least as much cross-layer redundancy.

\paragraph{Accuracy and serving throughput.}
On LongBench, the fused decoder retains \textbf{98.83\%} of the \texttt{bf16} score (58.39 vs.\ 59.08 across 400 prompts truncated at 24,000 tokens). SnapKV scores 57.24. At 32k on RULER it scores 85.0\% vs.\ 82.5\% for \texttt{bf16}, with 100\% on all three needle tasks. At 32k on one L4 (\cref{tab:llama_batch}), \texttt{bf16} fits one request at 13.0 tok/s. \kvbits\ reaches 102.0 tok/s at $B=75$ (7.84$\times$ peak throughput). At the largest successful batch of 79 requests, it holds 2.528M tokens, uses 23.14\,GB before capture, and decodes at 100.8 tok/s (101.2 tok/s in an isolated repeat). Batch 80 runs out of memory.

\begin{table}[!ht]
\centering
\caption{\textbf{Meta-Llama-3.1-8B-Instruct accuracy at 2\,KB/token ($64\times$ raw compression, 2.5\% codec overhead):} official 8-task LongBench ($400$ prompts/arm) and 32k free-running RULER ($40$ prompts/arm).}
\label{tab:llama_acc}
\footnotesize
\setlength{\tabcolsep}{3.2pt}
\begin{tabular}{@{}l cccccccc c cccc c@{}}
\toprule
& \multicolumn{9}{c}{Official 8-task LongBench} & \multicolumn{5}{c}{32k RULER} \\
\cmidrule(lr){2-10}\cmidrule(lr){11-15}
Method & Qasp & MFQA & Hotp & 2Wiki & Triv & PassR & GovR & LCC & \textbf{Avg} & S & MK & MV & VT & \textbf{Mean} \\
\midrule
Exact \texttt{bf16} & 46.74 & 58.93 & 59.75 & 45.72 & 89.75 & 100.0 & 18.50 & 53.25 & \textbf{59.08} & 100 & 100 & 100 & 30 & \textbf{82.5\%} \\
SnapKV ($500$ tok, orthog.) & 40.83 & 58.08 & 58.82 & 43.82 & 89.79 & 100.0 & 14.81 & 51.74 & 57.24 & -- & -- & -- & -- & -- \\
\textbf{\kvbits\ (64$\times$)} & \textbf{43.57} & \textbf{56.61} & \textbf{59.75} & \textbf{43.26} & \textbf{89.84} & \textbf{100.0} & \textbf{17.62} & \textbf{56.46} & \textbf{58.39} & \textbf{100} & \textbf{100} & \textbf{100} & \textbf{40} & \textbf{85.0\%} \\
\bottomrule
\end{tabular}
\end{table}

\begin{table}[!ht]
\centering
\caption{\textbf{Meta-Llama-3.1-8B-Instruct batched 32k decode on one 24\,GB L4} (real model, CUDA graph; \kvbits\ includes amortized 16-token encode, $0.73\text{--}1.11$\,ms/step). \texttt{bf16} runs out of memory at $B{=}2$ and \kvbits\ at $B{=}80$.}
\label{tab:llama_batch}
\footnotesize
\begin{tabular}{@{}r r ccc ccc@{}}
\toprule
& & \multicolumn{3}{c}{Exact \texttt{bf16} (FlashDecoding)} & \multicolumn{3}{c}{\textbf{\kvbits\ (2\,KB/tok, $64\times$ raw, 2.5\% codec)}} \\
\cmidrule(lr){3-5}\cmidrule(lr){6-8}
$B$ & Cached tok & Latency (ms) & Throughput & VRAM & Latency (ms) & Throughput & VRAM \\
\midrule
1 & 32k & 76.85 & 13.0 tok/s & 20.36 GB & \textbf{72.20} ($1.06\times$) & \textbf{13.8 tok/s} & \textbf{16.65 GB} \\
2 & 64k & OOM & -- & -- & \textbf{83.79} & \textbf{23.9 tok/s} & \textbf{16.74 GB} \\
3 & 96k & -- & -- & -- & \textbf{91.43} & \textbf{32.8 tok/s} & \textbf{16.82 GB} \\
4 & 128k & -- & -- & -- & \textbf{99.22} & \textbf{40.3 tok/s} & \textbf{16.90 GB} \\
8 & 256k & -- & -- & -- & \textbf{134.94} & \textbf{59.3 tok/s} & \textbf{17.24 GB} \\
16 & 512k & -- & -- & -- & \textbf{207.04} & \textbf{77.3 tok/s} & \textbf{17.92 GB} \\
32 & 1.024M & -- & -- & -- & \textbf{360.50} & \textbf{88.8 tok/s} & \textbf{19.27 GB} \\
64 & 2.048M & -- & -- & -- & \textbf{641.38} & \textbf{99.8 tok/s} & \textbf{21.93 GB} \\
75 & 2.4M & -- & -- & -- & \textbf{735.28} & \textbf{102.0 tok/s} & \textbf{22.83 GB} \\
79 & 2.528M & -- & -- & -- & \textbf{783.35} & \textbf{100.8 tok/s} & \textbf{23.14 GB} \\
80 & 2.56M & -- & -- & -- & OOM & -- & -- \\
\bottomrule
\end{tabular}
\end{table}

\subsection{Depth and Bandwidth Scaling: 64-Layer Qwen3-32B (\texorpdfstring{128$\times$}{128x}) and 96\,GiB Blackwell}
\label{sec:blackwell32b}

Two natural scaling questions remain: (1) does a fixed 2\,KB/token code still hold when model depth nearly doubles to $64$ layers (\textbf{128$\times$ raw compression}, $0.125$ bits per KV scalar), and (2) does direct code-space decoding still outperform FlashDecoding \texttt{bf16} on high-bandwidth $1.8$\,TB/s memory ($6\times$ the L4's $300$\,GB/s)? We answer both on a single 96\,GiB ($102.0$\,GB) NVIDIA RTX PRO 6000 Blackwell GPU (\texttt{sm\_120}).

\paragraph{64-layer Qwen3-32B accuracy at 128$\times$ compression.}
Keeping the exact same 2\,KB token geometry ($r{=}4{,}096$, $r_{\mathrm{layer}}{=}1{,}536$, $g{=}256$) compresses Qwen3-32B's $262{,}144$\,B/token cache by \textbf{128$\times$}, while the folded codec occupies only \textbf{806.8\,MB ($1.23\%$ of the $65.5$\,GB model weights)}, paid back after $3{,}102$ cached tokens of a single prompt. Despite packing $64$ layers into 2\,KB, 3,600-step KL healing ($2.3$\,h) converges smoothly from $1.303$ to \textbf{0.0350} repeat-copy KL ($0.0790$ filler KL). On official 8-task LongBench (\cref{tab:qwen32b_acc}, $400$ prompts/arm, non-thinking mode), \kvbits\ scores \textbf{49.62 vs.\ 49.33} (\textbf{100.59\%} of exact \texttt{bf16}), with $100\%$ on passage retrieval.\footnote{Raw non-chat LCC prompts elicit markdown code fences from the 32B hybrid model in both arms equally.} On 32k free-running RULER ($40$ prompts/arm), both \kvbits\ and exact \texttt{bf16} achieve \textbf{100.0\% across all four tasks}---including 10/10 on 5-hop variable tracking---while \kvbits\ finishes the end-to-end evaluation \textbf{1.86$\times$ faster} ($426$ vs.\ $792$\,s). Thus, cross-layer KV redundancy grows roughly proportionally with depth: doubling layers from $32$ to $64$ doubles raw compression to $128\times$ at a constant 2\,KB/token footprint without losing retrieval or QA accuracy.

\begin{table}[!ht]
\centering
\caption{\textbf{Qwen3-32B (64 layers) accuracy at 2\,KB/token ($128\times$ raw compression, 1.23\% codec overhead):} official 8-task LongBench ($400$ prompts/arm) and 32k free-running RULER ($40$ prompts/arm).}
\label{tab:qwen32b_acc}
\footnotesize
\setlength{\tabcolsep}{3.0pt}
\begin{tabular}{@{}l cccccccc c cccc c@{}}
\toprule
& \multicolumn{9}{c}{Official 8-task LongBench} & \multicolumn{5}{c}{32k RULER} \\
\cmidrule(lr){2-10}\cmidrule(lr){11-15}
Method & Qasp & MFQA & Hotp & 2Wiki & Triv & PassR & GovR & LCC & \textbf{Avg} & S & MK & MV & VT & \textbf{Mean} \\
\midrule
Exact \texttt{bf16} ($1\times$) & 44.33 & 50.31 & 63.40 & 52.04 & 53.75 & 100.0 & 15.77 & 15.03 & 49.33 & 100 & 100 & 100 & 100 & \textbf{100.0\%} \\
\textbf{\kvbits\ (128$\times$)} & \textbf{44.06} & \textbf{53.25} & \textbf{63.72} & \textbf{49.59} & \textbf{56.83} & \textbf{100.0} & \textbf{15.75} & \textbf{13.79} & \textbf{49.62} & \textbf{100} & \textbf{100} & \textbf{100} & \textbf{100} & \textbf{100.0\%} \\
\bottomrule
\end{tabular}
\end{table}

\paragraph{Serving throughput and 34M-token capacity on 96\,GiB Blackwell ($1.8$\,TB/s).}
\cref{tab:blackwell_batch} evaluates 32k batched decode on the 96\,GiB Blackwell card. At $1.8$\,TB/s bandwidth, fixed per-step codec matrix reads ($227$\,MB on 4B, $403$\,MB on 32B) add a small overhead at $B{=}1\text{--}3$, then amortize across the batch: on Qwen3-4B, \kvbits\ overtakes FlashDecoding \texttt{bf16} at $B{=}4$ ($196.0$ vs.\ $183.9$ tok/s), runs \textbf{1.44$\times$ faster} at \texttt{bf16}'s $B{=}19$ ceiling ($399.5$ vs.\ $277.6$ tok/s in $10.25$ vs.\ $97.84$\,GB), peaks at \textbf{583.0 tok/s} ($2.10\times$), and reaches an isolated limit of \textbf{$B{=}1{,}064$ simultaneous 32k sequences (34.05M cached tokens, 56.0$\times$ batch)} before OOM at $1{,}065$. On Qwen3-32B, \texttt{bf16} ($8.39$\,GB cache/request) peaks at $B{=}4$ ($55.9$ tok/s, $99.20$\,GB; note that an 80\,GB GPU would OOM at $B{=}2$), whereas \kvbits\ saves $7.47$\,GB even at $B{=}1$, surpasses \texttt{bf16}'s peak by $B{=}5$ ($56.9$ tok/s in $66.95$\,GB), reaches \textbf{160.3 tok/s} at $B{=}320$ (\textbf{2.87$\times$ peak}), and scales to \textbf{$B{=}336$ simultaneous 32k sequences (10.75M tokens, 84$\times$ batch)}.

\begin{table}[!ht]
\centering
\caption{\textbf{32k batched decode on one 96\,GiB RTX PRO 6000 Blackwell} ($1.8$\,TB/s GDDR7, \texttt{sm\_120}, CUDA graph incl.\ amortized 16-token encode). Qwen3-4B endpoint $B{=}1{,}064$ (OOM at $1{,}065$) confirmed in fresh processes.}
\label{tab:blackwell_batch}
\footnotesize
\setlength{\tabcolsep}{3.8pt}
\begin{tabular}{@{}l r r ccc ccc@{}}
\toprule
& & & \multicolumn{3}{c}{Exact \texttt{bf16} (FlashDecoding)} & \multicolumn{3}{c}{\textbf{\kvbits\ (2\,KB/tok, fused \texttt{sm\_120})}} \\
\cmidrule(lr){4-6}\cmidrule(lr){7-9}
Model & $B$ & Cached tok & Latency (ms) & Throughput & VRAM & Latency (ms) & Throughput & VRAM \\
\midrule
\multirow{7}{*}{\textbf{Qwen3-4B} ($72\times$)}
 & 1 & 32k & \textbf{12.34} & \textbf{81.0 tok/s} & 12.87 GB & 15.80 & 63.3 tok/s & \textbf{8.70 GB} \\
 & 4 & 128k & 21.75 & 183.9 tok/s & 27.03 GB & \textbf{20.41} ($1.07\times$) & \textbf{196.0 tok/s} & \textbf{8.96 GB} \\
 & 19 & 608k & 68.44 & 277.6 tok/s & 97.84 GB & \textbf{47.55} ($1.44\times$) & \textbf{399.5 tok/s} & \textbf{10.25 GB} \\
 & 20 & 640k & OOM & -- & -- & \textbf{48.00} & \textbf{416.7 tok/s} & \textbf{10.34 GB} \\
 & 128 & 4.10M & -- & -- & -- & \textbf{243.92} & \textbf{524.8 tok/s} & \textbf{19.55 GB} \\
 & 1024 & 32.77M & -- & -- & -- & \textbf{1756.52} & \textbf{583.0 tok/s} & \textbf{95.98 GB} \\
 & 1064 & 34.05M & -- & -- & -- & \textbf{1902.71} & \textbf{559.2 tok/s} & \textbf{99.39 GB} \\
\midrule
\multirow{6}{*}{\textbf{Qwen3-32B} ($128\times$)}
 & 1 & 32k & \textbf{54.31} & \textbf{18.4 tok/s} & 74.02 GB & 63.25 & 15.8 tok/s & \textbf{66.55 GB} \\
 & 4 & 128k & \textbf{71.57} & \textbf{55.9 tok/s} & 99.20 GB & 81.86 & 48.9 tok/s & \textbf{66.85 GB} \\
 & 5 & 160k & OOM & -- & -- & \textbf{87.88} & \textbf{56.9 tok/s} & \textbf{66.95 GB} \\
 & 32 & 1.02M & -- & -- & -- & \textbf{253.40} & \textbf{126.3 tok/s} & \textbf{69.73 GB} \\
 & 320 & 10.24M & -- & -- & -- & \textbf{1996.57} & \textbf{160.3 tok/s} & \textbf{98.65 GB} \\
 & 336 & 10.75M & -- & -- & -- & \textbf{2240.97} & \textbf{149.9 tok/s} & \textbf{100.26 GB} \\
\bottomrule
\end{tabular}
\end{table}

\section{Analysis and Ablations}
\label{sec:ablations}

\subsection{Bit-Width Bracketing: Why \texttt{int4} Is the Sweet Spot}
\label{sec:ablation_bits}

Can we compress further by storing 2-bit or binary ($\pm 1$) codes? \cref{tab:bits} compares \texttt{int1} ($M{=}2$), \texttt{int2} ($M{=}4$), and \texttt{int4} ($M{=}16$) under the same 600-step healing recipe at fixed code width ($r{=}4{,}096$, $r_{\mathrm{layer}}{=}1{,}536$, $g{=}256$). Dropping below \texttt{int4} hits a sharp retrieval cliff. Moving to \texttt{int2} increases 32k copy slips $5.7\times$ and drops perfect spans from $57\%$ to $5\%$. Moving to \texttt{int1} increases slips $20\times$ with $0\%$ perfect spans. At \texttt{int4}, a shared code already operates at $0.22\text{--}0.29$ bits per KV scalar, right at the rate-distortion knee for preserving 32k post-RoPE keys across all layers.

Going in the opposite direction also loses. At a matched $1{,}024$ B/token budget, $2{,}048$ \texttt{int4} variables strongly beat $1{,}024$ \texttt{int8} variables on 4k copy ($0.68$ vs.\ $0.48$ similarity) and perplexity ($12.95$ vs.\ $13.32$). Above 4 bits, adding more directions matters more than finer precision. Keeping the byte budget fixed with \texttt{int1} instead would expand $(E, D)$ and decode projections by $4\times$. Thus \texttt{int4} is cleanly bracketed on both sides ($\texttt{int1} < \texttt{int2} \ll \texttt{int4} > \texttt{int8}$).

\begin{table}[!ht]
\centering
\caption{\textbf{Bit-width ablation at fixed $(r{=}4{,}096, r_{\mathrm{layer}}{=}1{,}536, g{=}256)$} (Qwen3-0.6B-Base, 600 steps, 20 paired 32k DEV prompts).}
\label{tab:bits}
\small
\begin{tabular}{@{}l r c c c c@{}}
\toprule
Code precision & B/tok (raw ratio) & Train repeats KL & 32k slips / 100 [95\% CI] & Prefix / 48 & Perfect spans \\
\midrule
Exact \texttt{bf16} & 114,688 ($1\times$) & 0.000 & 0.49 [0.22, 0.83] & 40.7 & 80\% \\
\textbf{\texttt{int4} ($M{=}16$)} & \textbf{2,048 (56$\times$)} & \textbf{0.083} & \textbf{1.28 [0.79, 1.92]} & \textbf{33.5} & \textbf{57\%} \\
\texttt{int2} ($M{=}4$) & 1,024 ($112\times$) & 0.273 & 7.35 [5.06, 10.63] & 12.0 & \phantom{0}5\% \\
\texttt{int1} ($M{=}2$) & 512 ($224\times$) & 0.834 & 25.86 [18.58, 36.14] & \phantom{0}2.9 & \phantom{0}0\% \\
\bottomrule
\end{tabular}
\end{table}

\subsection{Per-Layer Read Width, Cyclic Sectors, and Block Skipping}
\label{sec:ablation_width}

\cref{tab:width} compares exact decode attention latency and 32k copy accuracy across per-layer read widths $r_{\mathrm{layer}}$ and open vs.\ cyclic layouts, all at the same 2\,KB/token total cache ($r{=}4{,}096$). Three findings stand out:
\begin{enumerate}
  \item \textbf{Sharding beats dense on both speed and accuracy.} Full-width $r_{\mathrm{layer}}{=}4{,}096$ reads $4{,}096$ B/tok/layer ($0.75\times$ \texttt{bf16}) and scores $1.50$ slips/100 ($52\%$ perfect). Sharding to $r_{\mathrm{layer}}{=}1{,}536$ speeds up attention by $2.7\times$ ($2.06\times$ faster than \texttt{bf16}) while improving accuracy.
  \item \textbf{Cyclic sectors beat open bands at zero GPU cost.} Wrapping the local slice modulo $r{-}g$ cuts copy slips by \textbf{30\%} at $r_{\mathrm{layer}}{=}1{,}024$ ($1.66 \to 1.16$, paired bootstrap $p{=}0.012$, 95\% CI $[-1.09, -0.07]$) and by \textbf{34\%} at $r_{\mathrm{layer}}{=}1{,}536$ ($1.28 \to 0.84$, $p{=}0.024$, 95\% CI $[-0.94, -0.01]$). Perfect spans jump from $57\%$ to $68.3\%$, beating 1,800-step dense $4{,}096$ ($0.87$ slips/100) in one-third the steps. In the Triton kernel, wrapping adds \textbf{0.00\,ms} overhead ($12.14$ vs.\ $12.16$\,ms on a 36-layer 32k CUDA-graphed microbenchmark).
  \item \textbf{Choosing $r_{\mathrm{layer}}{=}1{,}536$ over $1{,}024$.} Cyclic $r_{\mathrm{layer}}{=}1{,}024$ already beats open $r_{\mathrm{layer}}{=}1{,}536$ ($1.14$ vs.\ $1.28$ at matched $\text{lr}{=}2{\times}10^{-3}$) with $2.50\times$ faster attention and $33\%$ smaller codec weights. However, cyclic $r_{\mathrm{layer}}{=}1{,}536$ sits at a clear accuracy knee ($0.84$ vs.\ $1.14$ slips/100 and $68.3\%$ vs.\ $60.0\%$ perfect). Llama-3.1-8B confirms the same gap at 1,200 steps, with lower repeat KL ($0.0296$ vs.\ $0.0337$) and filler KL ($0.0439$ vs.\ $0.0479$).
\end{enumerate}

\paragraph{Why not Pass-2 block skipping?}
We also tried accelerating dense $r{=}4{,}096$ by skipping 32-token blocks whose max-head attention weight falls below $\epsilon$. At exact precision ($\epsilon{=}10^{-5}$), $98.7\%$ of blocks stay active across 16 query heads, giving no speedup. At $\epsilon{=}10^{-3}$, only $31.9\%$ of blocks remain and 1-step KL rises by just $0.0020$ nats, matching \texttt{bf16} speed. Yet free-running 48-token Phase A similarity drops sharply from $0.830$ to $0.688$. Sector sharding avoids this trap completely.

\begin{table}[!ht]
\centering
\caption{\textbf{Exact decode speed and 32k accuracy vs.\ per-layer read width $r_{\mathrm{layer}}$ and topology} (Qwen3-0.6B-Base, $r{=}4{,}096$ = 2\,KB/tok, 600 steps, 20 paired 32k DEV prompts; 28-layer attention latency, batch 1, L4, zero skipping). Each open vs.\ cyclic pair uses matched learning rates ($\text{lr}{=}10^{-3}$ for $1{,}024$; $\text{lr}{=}2{\times}10^{-3}$ for $1{,}536$ and $4{,}096$; cyclic $1{,}024$ reaches $1.14$ slips/100 at $\text{lr}{=}2{\times}10^{-3}$).}
\label{tab:width}
\footnotesize
\setlength{\tabcolsep}{3.6pt}
\begin{tabular}{@{}l r cc cc ccc@{}}
\toprule
Layout ($r_{\mathrm{layer}}$) & HBM/layer & 32k attn & vs.\ \texttt{bf16} & 128k attn & vs.\ \texttt{bf16} & Slips/100 [95\% CI] & Prefix/48 & Perfect \\
\midrule
Exact \texttt{bf16} & 4,096 B/tok & 14.67 ms & 1.00$\times$ & 57.20 ms & 1.00$\times$ & 0.49 [0.22, 0.83] & 40.7 & 80.0\% \\
\midrule
Open band (1,024) & 1,024 B/tok & 5.87 ms & 2.50$\times$ & 21.52 ms & 2.66$\times$ & 1.66 [1.09, 2.39] & 30.7 & 48.0\% \\
Cyclic sector (1,024) & 1,024 B/tok & \textbf{5.87 ms} & \textbf{2.50$\times$} & \textbf{21.52 ms} & \textbf{2.66$\times$} & 1.16 [0.76, 1.65] & 34.0 & 60.0\% \\
\midrule
Open band (1,536) & 1,536 B/tok & 7.12 ms & 2.06$\times$ & 29.79 ms & 1.92$\times$ & 1.28 [0.79, 1.92] & 33.5 & 57.0\% \\
\textbf{Cyclic sector (1,536)} & \textbf{1,536 B/tok} & \textbf{7.12 ms} & \textbf{2.06$\times$} & \textbf{29.79 ms} & \textbf{1.92$\times$} & \textbf{0.84 [0.49, 1.23]} & \textbf{37.2} & \textbf{68.3\%} \\
\midrule
Dense (4,096) & 4,096 B/tok & 19.48 ms & 0.75$\times$ & 71.32 ms & 0.80$\times$ & 1.50 [1.24, 1.78] & 31.8 & 52.0\% \\
\bottomrule
\end{tabular}
\end{table}

\subsection{Healing Ingredients and Position-Horizon Diagnosis}
\label{sec:ablation_heal}

\paragraph{Repeat-copy supervision and training length.}
On 60 paired 32k DEV prompts (Qwen3-0.6B), removing repeat-copy supervision raises 600-step slips/100 from $1.50$ to $1.93$ (compared to $3.03$ for frozen MSE and $0.43$ for \texttt{bf16}). Training longer ($1{,}800$ steps) with global+band sharding and position jumps lowers slips to $0.71$.

\paragraph{Position-horizon boundary effect.}
Early runs showed a sharp drop between Phase A ($0.925$ similarity) and Phase B ($0.662$ similarity at positions $32{,}000\text{--}32{,}192$). This turned out to be a position-boundary effect rather than closed-loop drift. Moving the exact same prefill spans back to position $30{,}000$ raised perfect recall from $25\%$ to $58\%$, because training with $S_{\mathrm{pos}}{=}32{,}768$ never placed repeat sources above position $30{,}720$. Extending $S_{\mathrm{pos}}$ to $36{,}864$ for $400$ extra steps raised Phase B perfect recall from $28\%$ to $61\%$ ($0.828$ similarity), so we used $S_{\mathrm{pos}}{=}36{,}864$ from step 0 on Qwen3-4B and Llama-3.1-8B.

\section{Related Work}
\label{sec:related}

\paragraph{Per-layer KV quantization and eviction.}
KIVI \citep{liu2024kivi} and KVQuant \citep{hooper2024kvquant} quantize keys per-channel and values per-token down to 2 bits, preserving accuracy at $5\text{--}8\times$ compression. Eviction methods such as StreamingLLM \citep{xiao2024streamingllm}, H2O \citep{zhang2023h2o}, and SnapKV \citep{li2024snapkv} discard tokens to fit fixed memory budgets, sacrificing recall of evicted context. Our approach is orthogonal to eviction and can compress whatever tokens an eviction policy retains. PQCache \citep{zhang2024pqcache} and Lexico \citep{kim2024lexico} compress per-layer KV vectors via product quantization or sparse coding, whereas \kvbits\ shares one code across all layers and attends in code space.

\paragraph{Latent and cross-layer KV compression.}
Multi-Head Latent Attention (MLA; \citealt{liu2024deepseekv2}) compresses keys and values into a per-layer latent during pretraining and absorbs up-projections into query/output matrices---the same algebraic absorption \kvbits\ generalizes across \emph{all $L$ layers} post-hoc onto pretrained GQA models in \texttt{int4}. MiniCache \citep{liu2024minicache} merges adjacent layers' caches ($\sim 2\times$ compression). Most closely related are KVTC \citep{staniszewski2026kvtc} ($16\text{--}40\times$ via cross-layer PCA, DP quantization, and DEFLATE, but storage-only) and PiedPiperKV \citep{piedpiperkv2026} ($27\text{--}47\times$ cross-layer latent with self-distillation, but reconstructing K/V per layer at $1.6\text{--}2.3\times$ decode slowdown). \kvbits\ achieves higher compression ($56\text{--}128\times$), avoids materialization entirely, and runs \emph{faster} than \texttt{bf16}.

\section{Discussion, Limitations, and Future Work}
\label{sec:discussion}

\paragraph{Limitations.}
(1) \kvbits\ computes exact prefill attention while encoding tokens, so prefill latency matches \texttt{bf16} (while peak prefill VRAM drops by $3.6$\,GB on Qwen3-4B). (2) The folded codec adds fixed parameter overhead ($453.8$\,MB on Qwen3-4B, $5.6\%$; $403.4$\,MB on Llama-3.1-8B, $2.5\%$; $806.8$\,MB on Qwen3-32B, $1.2\%$; break-even near $3{,}100\text{--}3{,}300$ tokens at $B{=}1$), negligible for long-context or batched serving but not sub-3k single prompts. Reading $(W_K, W_V)$ costs $227\text{--}403$\,MB/step ($<0.8$\,ms on L4, $<0.25$\,ms on $1.8$\,TB/s Blackwell) and amortizes across $B$; throughput on $3.35$\,TB/s H100/B200 remains unmeasured. (3) Post-RoPE coding scopes accuracy to the healed horizon $S_{\mathrm{pos}}$ (extending to 128k simply sets $S_{\mathrm{pos}} > 128\text{k}$ offline). Testing on 70B+ / MoE models and long chain-of-thought reasoning traces remains future work. (4) Eager PyTorch \texttt{model.generate()} still incurs Python dispatch overhead. Wrapping the decode loop in a built-in CUDA graph is straightforward engineering.

\paragraph{Future work.}
(1) \emph{Native long-context training:} while the 2\,KB token makes million-token caches practical at inference, models are rarely trained at such lengths. Integrating our shared cyclic-sector cache and straight-through \texttt{int4} quantization into pretraining or long-context continual pretraining---a cross-layer generalization of MLA---would let models learn natively at extreme contexts while inheriting zero-materialization inference. (2) \emph{Online decoder adaptation:} because $D_\ell$ is linear in the stored codes $z_t$, \kvbits\ admits closed-form server-side updates of $D_\ell$ via running sufficient statistics without re-encoding cached tokens, enabling continual test-time domain adaptation.

\clearpage
\bibliography{refs}

\end{document}